\documentclass{article}
\usepackage{arxiv_template}
\usepackage{microtype,placeins,nicefrac}
\hypersetup{pdfauthor={Tianyi Shi, Hanqun Cao, Yuhao Li, Pheng-Ann Heng, Weitao Du, Shengchao Liu},
  pdftitle={Observation-Adaptive Spatiotemporal Positional Encoding: A State-Space Perspective}}
\definecolor{gold}{RGB}{255,223,100}
\definecolor{silver}{RGB}{210,210,210}
\definecolor{bronze}{RGB}{210,165,105}

\newcommand{\stpe}[1]{SpatiotemporalPE}
\newcommand{\stcoord}[1]{Spatiotemporal Coordinate}
\newcommand{\f}[1]{intrinsic time coordinate}

\title{\fontsize{13pt}{16pt}\selectfont
Observation-Adaptive Spatiotemporal Positional Encoding:\texorpdfstring{\\}{ }%
A State-Space Perspective}

\author{%
  Tianyi Shi$^{1,2,*}$, ~ Hanqun Cao$^{2,*}$, ~ Yuhao Li$^{1,2}$,\\
  Pheng-Ann Heng$^{2}$, ~ Weitao Du$^{3}$, ~ Shengchao Liu$^{1,2}$\\[0.5em]
  $^{1}$ \textit{Wave Intelligence Lab}\\
  $^{2}$ \textit{Department of Computer Science and Engineering, The Chinese University of Hong Kong}\\
  $^{3}$ \textit{Individual Researcher}\\[0.3em]
  {\small $^{*}$These authors contributed equally to this work.}
}
\date{}

\begin{document}
\maketitle

\begin{abstract}\vspace{-0.5em}
Spatiotemporal perception is central to physical intelligence. Existing approaches focus primarily on the spatial structure of observations and adopt clock time as the time coordinate. In essence, clock time is measured by reference to physical processes external to the system being modeled, historically the rotation of the Earth and, in modern timekeeping, atomic transitions in cesium-133. A key limitation of using clock time is that the elapsed time does not necessarily reflect the magnitude of state changes in the physical system. To address this limitation, we introduce an intrinsic time coordinate whose increments depend on the magnitude of the system's own state changes. Specifically, we employ a state-space model to estimate these increments from noisy observations and accumulate them to model the intrinsic time coordinate. We then combine this intrinsic time coordinate with spatial coordinates to construct \stpe{}, a positional encoding method that allows Transformers to better perceive spatiotemporal changes. To verify the effectiveness of \stpe{}, we conduct experiments across two distinct physical scales: molecular systems at the microscopic scale and videos at the macroscopic scale. Across three multi-trajectory molecular dynamics benchmarks, \stpe{} achieves the best results on all four metrics and reduces mean absolute error by up to 10.9\% relative to the strongest baseline on each benchmark. For video action recognition, \stpe{} improves mean top-1 accuracy from 48.63\% to 50.26\%.
\end{abstract}

\section{Introduction}
\label{sec:introduction}

Spatiotemporal perception is central to physical intelligence because understanding a physical process requires tracking how its spatial structure changes over time~\citep{lake2017building,lecun2022path,kipf2018neural,hafner2019learning}.
In molecular dynamics (MD), trajectories capture such changes in molecular configurations~\citep{chodera2014markov,mardt2018vampnets,jing2024mdgen,guo2025assembleflow}, including the motion of a ligand relative to its binding pocket~\citep{siebenmorgen2024misato,janson2025generation,libouban2025spatiotemporal,noe2020machine,liu2025neuralmd,feng2026biomd}.
A single snapshot can show the ligand near the pocket, but determining whether it is approaching the pocket or moving away requires tracking its position across snapshots.
The same ambiguity arises when interpreting motion in video~\citep{ha2018worldmodels,bardes2024vjepa,assran2025vjepa2,finn2016unsupervised}. A single frame may show a partly open door. Comparing successive frames reveals whether the door is opening or closing and how much its angle has changed.
In both settings, a model must represent spatial structure~\citep{bronstein2021geometric,satorras2021en,fuchs2020se3transformer,liao2023equiformer,batzner2022equivariant,batatia2022mace} and track the direction and magnitude of state changes across observations~\citep{chen2018neuralode,sanchezgonzalez2020learning,pfaff2021learning}.

Existing work has focused on modeling spatial structure within individual observations. In MD, this includes modeling the local arrangement of atoms in a molecular snapshot~\citep{batzner2022equivariant}. In video, spatial models capture the appearance of objects and scenes within a single frame~\citep{simonyan2014twostream}.
To model how these structures evolve over time, existing methods typically use clock time to indicate when each observation occurs.
Clock time is measured by tracking regular state changes external to the system being modeled, as when we use Earth's rotation to mark the passage of days.
More generally, we refer to a time coordinate defined independently of the system's own state changes as an external time coordinate.
Common examples include simulation time in MD~\citep{siebenmorgen2024misato,liu2025neuralmd} and the frame index in video~\citep{feichtenhofer2019slowfast}.

A key limitation of an external time coordinate is that its intervals do not necessarily reflect the magnitude of state changes in the system being modeled.
For example, a ligand may undergo the same conformational change over different durations in two MD trajectories.
To address this limitation, we use the system's own state changes as the reference for an intrinsic time coordinate.
Each interval in this coordinate reflects the magnitude of state changes between successive observations.

\begin{figure}[!t]
    \centering
    \includegraphics[width=0.77\linewidth]{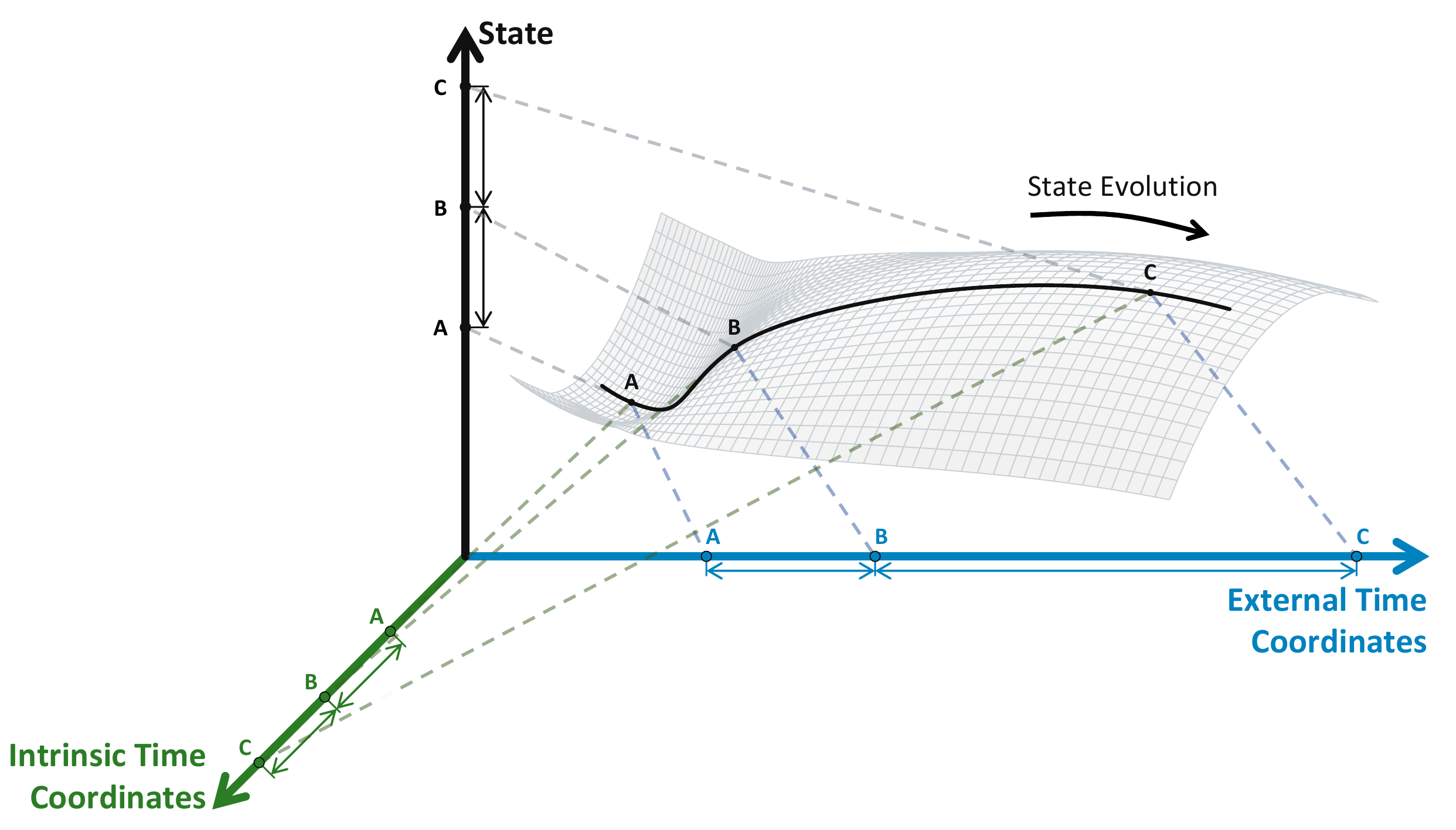}
    \caption{
    State evolution mapped onto different time coordinates. Changes of the same magnitude can span different external time intervals. Under our state-space model, each interval in the \f{} is proportional to the expected squared magnitude of the corresponding latent state change.
    }
    \label{fig:introduction}
\end{figure}

To construct this intrinsic time coordinate, we start from differences between successive observations.
These differences reflect both changes in the system's state and observation noise.
We therefore use a state-space model~\citep{kalman1960new,revach2022kalmannet} to estimate intrinsic time intervals while accounting for observation noise.
We accumulate these intervals to obtain the \f{} (\Cref{fig:introduction}).
We then combine the \f{} with spatial coordinates to form \stpe{}, a positional encoding (PE) for Transformers.
By jointly encoding spatial positions and the magnitude of state changes, \stpe{} helps Transformers better perceive spatiotemporal changes.

Across three multi-trajectory MD benchmarks, \stpe{} reduces mean absolute error (MAE) by up to 10.9\% relative to the strongest baseline on each benchmark.
After masked video pretraining and fine-tuning for action recognition, \stpe{} improves mean top-1 accuracy from 48.63\% to 50.26\%.

\section{Related Work}

\paragraph{Positional Encoding.}
Rotary Position Embedding (RoPE) encodes position by applying position-dependent rotations to query and key vectors~\citep{su2021roformer}. Its key property is that the inner product between two rotated representations depends explicitly on their relative positional displacement~\citep{su2021roformer}, making RoPE particularly suitable for attention over structured sequences. Beyond fixed positional indices, recent work has explored learned, context-dependent, data-adaptive, and signal-aware positional representations~\citep{kazemi2019time2vec,golovneva2024contextual,zheng2024dape,irani2025dywpe,irani2025positional}. InertialAR~\citep{li2026inertialar} and InertialGenome~\citep{zhou2026inertialgenome} combine inertial frames with geometry-aware positional encoding for 3D molecule generation and chromosome reconstruction, respectively. Temporal forecasting models also capture dependencies across observations through autocorrelation~\citep{wu2021autoformer} or frequency-domain operations~\citep{zhou2022fedformer}.
Concurrent work on MinkowskiPE~\citep{li2026minkowskipe} uses spatial and time coordinates to parameterize Lorentz transformations of query and key vectors. Our work focuses on constructing an intrinsic time coordinate from observations to reflect the magnitude of state changes.

\paragraph{Molecular Dynamics Modeling.}
Equivariant architectures such as Equiformer incorporate three-dimensional symmetry into atomistic representations~\citep{liao2023equiformer}, while MDGen formulates molecular trajectory prediction as conditional generative modeling~\citep{jing2024mdgen}. For protein-ligand binding dynamics, NeuralMD introduces a physics-informed, multi-grained group-symmetric model together with second-order neural ODE and SDE solvers~\citep{liu2025neuralmd}. More recently, BioMD adopts a hierarchical forecasting-and-interpolation framework to generate long-timescale all-atom protein-ligand trajectories~\citep{feng2026biomd}. These methods primarily advance the representation or prediction of three-dimensional molecular states, whereas \stpe{} complements them by introducing an intrinsic time coordinate for spatiotemporal attention.

\paragraph{Video Modeling.}
Video Transformers commonly organize visual tokens by their spatial and time coordinates. TimeSformer factorizes space-time attention~\citep{bertasius2021space}, while ViViT studies different spatiotemporal tokenization and attention structures for video representation learning~\citep{arnab2021vivit}. Masked visual pretraining learns representations by predicting masked image or video content from visible tokens~\citep{he2022masked,wei2022masked}. VideoMAE establishes a simple and data-efficient framework for this task using high-ratio tube masking and video reconstruction~\citep{tong2022videomae}. For positional encoding, VideoRoPE extends rotary positional encoding to three-dimensional spatiotemporal coordinates, assigning lower-frequency components to the time coordinate and introducing a diagonal coordinate layout with adjustable temporal spacing~\citep{wei2025videorope}.
\section{Problem Formulation}
\label{sec:preliminary}

As discussed in \Cref{sec:introduction}, we construct an intrinsic time coordinate whose intervals reflect the magnitude of state changes.

\subsection{Observation Model}
To estimate the magnitude of state changes from noisy observations, we first model the relationship between each observation and the underlying state.
Let $\{t_k\}_{k=1}^{K}$ denote the external time coordinates, where $t_k$ may represent a simulation step, physical timestamp, or video frame index depending on the task. At external time $t_k$, $S_k\in\mathbb{R}^{d_o}$ denotes the underlying system state, while $O_k\in\mathbb{R}^{d_o}$ denotes the task-dependent observation. Following the state-space formulation~\citep{kalman1960new,sarkka2013bayesian,fraccaro2017disentangled,krishnan2017structured}, we assume
\begin{equation}
\label{eq:ObsDef}
    O_k = S_k + \epsilon_k,
    \qquad
    \epsilon_k \sim \mathcal{N}(0,r_k I_{d_o}),
\end{equation}
where $\epsilon_k$ is the observation noise, $r_k$ is its local per-dimension variance, and $I_{d_o}$ is the $d_o\times d_o$ identity matrix.

\subsection{Spatiotemporal Task Formulation}
In the observation model of \Cref{eq:ObsDef}, what constitutes an observation $O_k$ depends on the spatiotemporal task.
Each observation $O_k$ at external time $t_k$ is represented by one or more tokens. We associate each token $i\in\{1,\ldots,N\}$ with a task-dependent spatial coordinate $g_i$, such as an atom coordinate or a video-patch grid position, and collect all spatial coordinates as $\mathcal{G}=\{g_i\}_{i=1}^{N}$.

Let $\mathcal{O}=\{O_k\}_{k=1}^{K}$ denote the observation sequence and $\theta$ denote the model parameters.
Formally, we consider spatiotemporal predictors of the form
\begin{equation} \label{eq:PredDef}
    Y
    =
    F_{\theta}
    \left(
        \mathcal{O},
        \mathcal{G},
        \{t_k\}_{k=1}^{K};
        \mathcal{C}
    \right),
\end{equation}
where $\mathcal{C}$ denotes optional task-specific conditioning information and $Y$ is the task target. We mainly consider two spatiotemporal tasks, Molecular Dynamics Simulation and Masked Video Modeling.

\textbf{Molecular Dynamics Simulation.}
The observation sequence $\mathcal{O}$ contains historical ligand snapshots, and $g_i$ is the three-dimensional coordinate of an atom-level token. The external time coordinates $\{t_k\}_{k=1}^{K}$ are the corresponding simulation steps, while $\mathcal{C}$ contains the fixed protein context. The task target $Y$ is the future ligand trajectory.

\textbf{Masked Video Modeling.}
An input video is divided into spatiotemporal tokens and partially masked. The observation sequence $\mathcal{O}$ contains the visible video-token features, and $g_i$ is the spatial patch-grid coordinate of a token. The external time coordinates $\{t_k\}_{k=1}^{K}$ specify the corresponding frame indices, while $\mathcal{C}$ specifies the masking pattern. The task target $Y$ consists of the masked video tokens to be reconstructed.

In both tasks, the external time coordinate $t_k$ specifies when each observation $O_k$ is obtained.
However, the interval between successive observations need not reflect the magnitude of the underlying state change.
Given $\mathcal{O}$ and $\{t_k\}_{k=1}^{K}$, we therefore seek to construct an intrinsic time coordinate whose intervals reflect the magnitude of state changes while accounting for observation noise.

\section{\stpe{}}
\label{sec:stpe}

We construct the \f{} from differences between successive observations and combine it with spatial coordinates to form \stpe{}.

\begin{figure}[!t]
    \centering
    \includegraphics[width=0.88\linewidth]{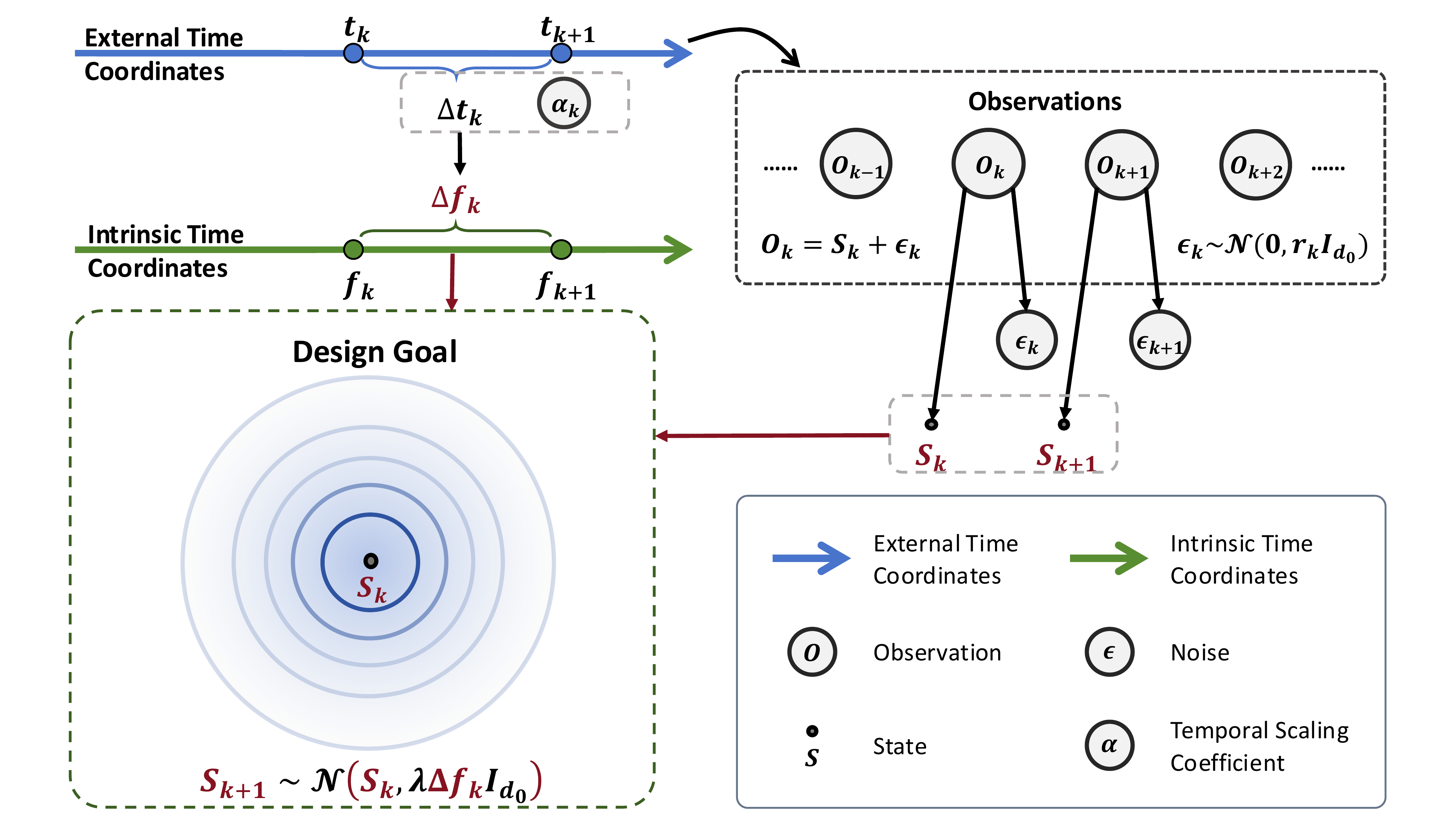}
    \caption{Construction of the \f{}. The interval $\Delta f_k$ is proportional to the expected squared magnitude of the state change. We estimate $\Delta f_k=\alpha_k\Delta t_k$ from observation differences while accounting for observation noise.}
    \label{fig:obsdiff}
\end{figure}

\subsection{Intrinsic Time Coordinate \texorpdfstring{$f$}{f}}
\label{sec:tmap}

Given an observation sequence $\mathcal{O}=\{O_k\}_{k=1}^K$ at external times $t_1,\ldots,t_K$, we seek to construct an intrinsic time coordinate $f_k$ for each observation $O_k$.
For $1\leq k<K$, let $\Delta t_k=t_{k+1}-t_k>0$ denote the external time interval. We define the corresponding intrinsic time interval as
\begin{equation}
\label{eq:TimeScaling}
    \Delta f_k=f_{k+1}-f_k=\alpha_k\Delta t_k,
\end{equation}
where $\alpha_k\geq 0$ is the temporal scaling coefficient.
With $f_1=0$, constructing the \f{} reduces to estimating $\alpha_k$ for each interval.
To make $\Delta f_k$ reflect the magnitude of the latent state change $\Delta S_k=S_{k+1}-S_k$ (\Cref{fig:obsdiff}), we introduce a scale $\lambda>0$ shared across the sequence and assume
\begin{equation}
\label{eq:VariationModel}
    \Delta S_k \sim \mathcal{N}\!\left(0,\lambda\Delta f_k I_{d_o}\right).
\end{equation}
Under this assumption, $\Delta f_k$ is proportional to the expected squared magnitude of the state change $\Delta S_k$.

Since $\Delta S_k$ is not directly observed, we estimate $\alpha_k$ from the observation difference $\Delta O_k=O_{k+1}-O_k$.
By \Cref{eq:ObsDef}, $\Delta O_k=\Delta S_k+\epsilon_{k+1}-\epsilon_k$.
We assume that $\Delta S_k$, $\epsilon_k$, and $\epsilon_{k+1}$ are mutually independent.
Under the local approximation $r_{k+1}\approx r_k$, the state change model in \Cref{eq:VariationModel} yields
\begin{equation}
\label{eq:DeltaODist}
    \Delta O_k \sim \mathcal{N}\!\left(0,\left(\lambda\Delta f_k+2r_k\right)I_{d_o}\right).
\end{equation}

Let $v_k=\|\Delta O_k\|_2/\sqrt{d_o}$. By \Cref{eq:TimeScaling,eq:DeltaODist}, $\mathbb{E}[v_k^2]=\lambda\alpha_k\Delta t_k+2r_k$.
To reduce fluctuations in the pointwise estimate of $\alpha_k$ (\Cref{sec:appendix_alpha}), we average $v_m^2$ over a window $W_k\subseteq\{1,\ldots,K-1\}$ centered at $t_k$.
After correcting for observation noise and enforcing nonnegativity, we obtain
\begin{equation}
\label{eq:AlphaWindowDef}
    \alpha_k
    = \frac{1}{\lambda\Delta t_k}\operatorname{ReLU}\!\left(
    \frac{1}{|W_k|}\sum_{m\in W_k} v_m^2-2r_k
    \right).
\end{equation}
We estimate $r_k$ locally and use the external time intervals to calibrate $\lambda$ across the input sequence (\Cref{sec:appendix_param}).
Accumulating the scaled intervals gives the \f{}
\begin{equation}
    f_1=0,\qquad
    f_k=\sum_{m=1}^{k-1}\alpha_m\Delta t_m,\qquad 2\leq k\leq K.
\end{equation}

\subsection{\stpe{} Framework}
\label{sec:stpe_framework}

All tokens in observation $O_k$ share the intrinsic time coordinate $f_k$.
For token $i$, we combine $f_k$ with the spatial coordinate $g_i$ from \Cref{sec:preliminary} to form its \stcoord{} $\tau_{i,k}$.
Writing $M_{\mathrm{pos}}$ for the number of components and $\tau_{i,k}^{(m)}$ for component $m$, we define
\begin{equation}
\label{eq:tau}
    \tau_{i,k}=\tau(g_i,f_k)
    =\left(\tau_{i,k}^{(1)},\ldots,\tau_{i,k}^{(M_{\mathrm{pos}})}\right)
    \in\mathbb{R}^{M_{\mathrm{pos}}}.
\end{equation}
When the spatial coordinate depends on $t_k$, we write $g_{i,k}$ for $g_i$.

We apply Rotary Position Embedding (RoPE)~\citep{su2021roformer} to each component of $\tau_{i,k}$.
Let $R_m(x)$ denote the RoPE rotation for coordinate value $x$ on the $m$-th block of a query or key vector.
The joint rotation is
\begin{equation}
    R(\tau_{i,k})=\operatorname{diag}\!\left(
    R_1(\tau_{i,k}^{(1)}),\ldots,
    R_{M_{\mathrm{pos}}}(\tau_{i,k}^{(M_{\mathrm{pos}})})\right).
\end{equation}
For a query $q_{i,k}$ and a key $k_{j,\ell}$ from tokens $i$ and $j$ at $t_k$ and $t_\ell$, respectively, the relative-position property of RoPE gives
\begin{equation}
    \bigl(R(\tau_{i,k})q_{i,k}\bigr)^\top
    \bigl(R(\tau_{j,\ell})k_{j,\ell}\bigr)
    =q_{i,k}^\top R(\tau_{j,\ell}-\tau_{i,k})k_{j,\ell}.
\end{equation}
For $\ell>k$, the time component of this relative position in both tasks is $f_\ell-f_k=\sum_{m=k}^{\ell-1}\Delta f_m$.
\Cref{sec:instantiation_tau} shows how to combine $f_k$ with atom positions in molecular dynamics and patch positions in masked video modeling.

\section{Instantiations of \stcoord{} \texorpdfstring{$\tau$}{tau}}
\label{sec:instantiation_tau}

\Cref{sec:stpe_framework} defines the general interface $\tau_{i,k}=\tau(g_i,f_k)$, whose task-specific form must be specified. And \Cref{sec:tmap} gives the detail of the \f{} $f_k$. This section instantiates $\tau$ and describes the corresponding computation pipelines for molecular dynamics simulation and masked video modeling.

\begin{figure}[!t]
    \centering
    \includegraphics[width=0.97\linewidth]{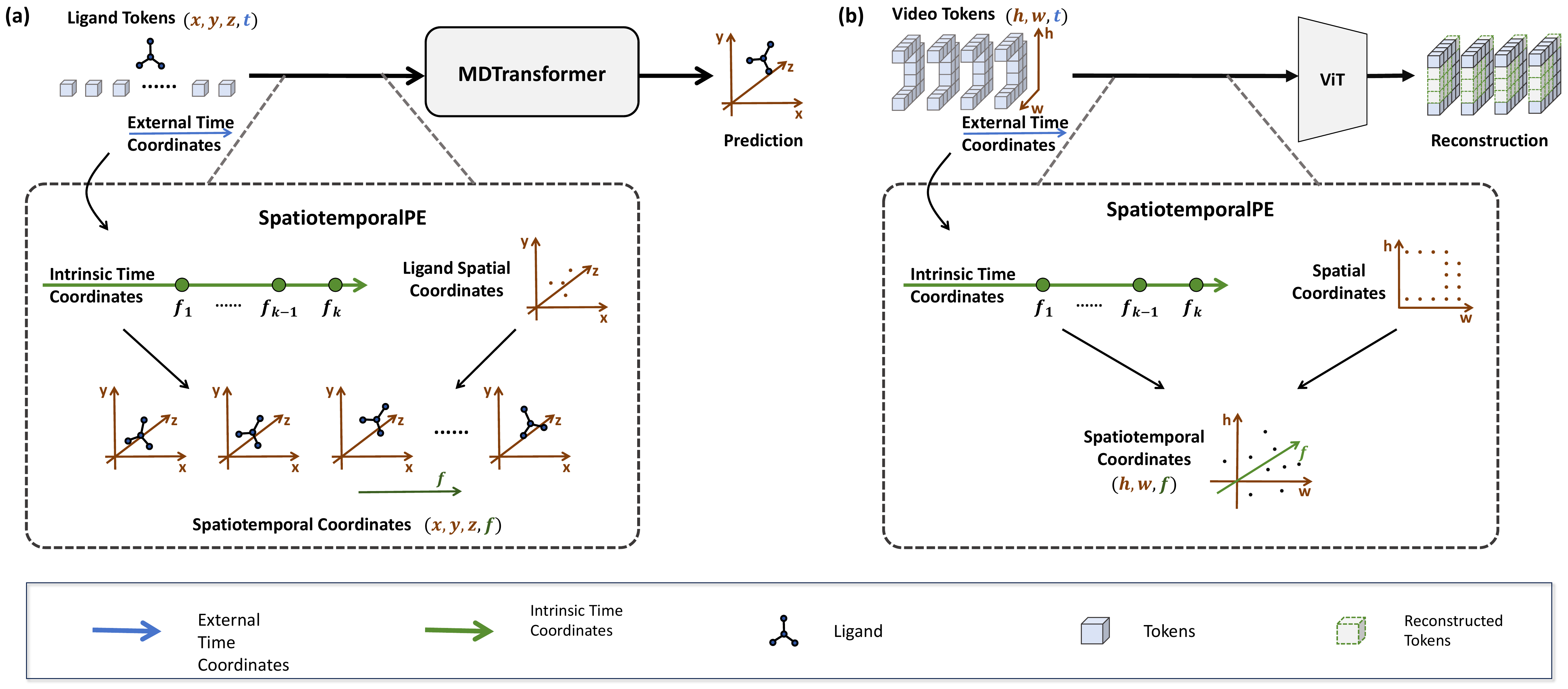}
    \caption{
    Instantiations and pipelines of the two tasks.
    (a) Molecular dynamics predicts the next molecular snapshot and appends it to the input trajectory for autoregressive prediction.
    (b) Masked video modeling reconstructs masked tokens from visible video tokens.
    }
    \label{fig:instantiations}
\end{figure}

\subsection{Molecular Dynamics Simulation}
\label{sec:md_instantiation}

For ligand atom token $i$ at external time $t_k$, let
$g_{i,k}=(\tilde{x}_{i,k},\tilde{y}_{i,k},\tilde{z}_{i,k})$
denote its spatial coordinate in the shared inertial frame.
We replace the external time coordinate $t_k$ with the intrinsic time coordinate $f_k$ and apply positional encoding to the resulting spatiotemporal coordinate
\begin{equation}
    \tau_{i,k}^{\mathrm{MD}}
    = (g_{i,k}, f_k)
    = (\tilde{x}_{i,k},\tilde{y}_{i,k},\tilde{z}_{i,k},f_k).
\end{equation}
The MD-specific computation of $f_k$ is described in Appendix~E.

\subsection{Masked Video Modeling}
\label{sec:mvm_instantiation}

As illustrated in \Cref{fig:instantiations}(b), the masked video modeling instantiation replaces the coordinates $(h,w,t)$ with $(h,w,f)$. The video tokens at each external time coordinate $t_k$ form the observation $O_k$ used to estimate $f_k$.

For a token $i$ at $t_k$ with spatial patch-grid coordinate $g_i=(h_i,w_i)$, we construct
\begin{equation}
\label{eq:tau_mvm}
    \tau_{i,k}^{\mathrm{MVM}}
    =
    \tau^{\mathrm{MVM}}(g_i,f_k)
    =
    (h_i,w_i,f_k)
    \in
    \mathbb{R}^{3}.
\end{equation}
The spatiotemporal coordinates are used by the encoder and passed to the decoder together with the target reconstruction positions.

\section{Experiments}
\label{sec:exp}

\subsection{Experimental Setup}

\paragraph{Molecular Dynamics setup.}
We follow the NeuralMD protocol on MISATO, a protein-ligand dynamics dataset in which each complex has a 100-snapshot trajectory. We adopt the semi-flexible setting (rigid protein, flexible ligand) and consider two regimes: \emph{single-trajectory prediction}, splitting each trajectory into the first 80 snapshots for training and the last 20 for testing; and \emph{multi-trajectory prediction} on MISATO-100, MISATO-1000, and MISATO-All, where each data point is one full trajectory and the train/val/test sets contain disjoint complexes. We report MAE (and RMSE for multi-trajectory prediction) for reconstruction; \textbf{Matching}, the MSE of pairwise atomic distances, for geometric fidelity; and \textbf{Stability}, the fraction of atom pairs whose predicted distance is within $\Delta = 0.5$\,\AA{} of ground truth, for long-rollout physical plausibility. Full data construction, splits, and the three-seed configuration are detailed in \Cref{app:md_setup}.

\paragraph{Masked Video Modeling setup.}
We evaluate masked video modeling using the VideoMAE pipeline:
a video is divided into spatiotemporal tokens, and the model reconstructs masked tokens from visible tokens during pretraining.
We use a ViT-S/16 backbone with 16-frame clips at a spatial resolution of $224\times224$, sampled with a temporal stride of 2.
Pretraining uses tube masking with a masking ratio of 0.9.
For \stpe{}, the intrinsic time coordinate $f_k$ is computed from visible tokens only.
To obtain the \stpe{} results in \Cref{tbl:hmdb51_mvm}, we retain the VideoMAE backbone and change only the time coordinate supplied to RoPE, replacing $(h_i,w_i,t_k)$ with $(h_i,w_i,f_k)$.
For each of the three official splits of HMDB51~\citep{kuehne2011hmdb}, we pretrain on the training videos for 4,800 epochs and fine-tune on the same training set for 50 epochs on the action recognition task.
We evaluate each fine-tuned model on the corresponding test set.
We report Top-1 and Top-5 classification accuracy for each split, together with their arithmetic means across the three splits.
These downstream classification results assess the transferability of representations learned through masked video pretraining.

\paragraph{Compute resources.}
For the molecular dynamics experiments, training on MISATO-All used a single 96GB NVIDIA RTX PRO 6000 GPU and took approximately 12 hours per epoch.
For masked video modeling, the complete pretraining, fine-tuning, and evaluation pipeline used two GPUs and took approximately 24 hours per HMDB51 split.

\begin{table}[!t]
    \centering
    \caption{Results on ten single-trajectory binding dynamics predictions in the semi-flexible setting. The results for VerletMD through NeuralMD-SDE are reported in Table~2 of \citet{liu2025neuralmd}. The \textbf{best} result in each column is shown in bold and the \underline{second-best} is underlined.}
    \label{tbl:single_traj_results}
    \fontsize{8.5pt}{10.3pt}\selectfont
    \setlength{\tabcolsep}{1pt}
    \renewcommand{\arraystretch}{1.0}
    \begin{tabular*}{\linewidth}{@{\extracolsep{\fill}}llcccccccccc@{}}
        \toprule
    Method & Metric & 5WIJ & 4ZX0 & 3EOV & 4K6W & 1KTI & 1XP6 & 4YUR & 4G3E & 6B7F & 3B9S \\
    \midrule
    \multirow{3}{*}{VerletMD}
     & MAE       & 14.629 & 21.278 & 27.960 & 15.428 & 18.157 & 13.753 & 16.764 & 5.111  & 31.934 & 19.473 \\
     & Matching  & 5.459  & 7.971  & 13.588 & 7.505  & 7.467  & 4.672  & 9.555  & 3.388  & 21.691 & 0.923  \\
     & Stability & 24.360 & 19.168 & 13.067 & 15.441 & 19.352 & 28.129 & 16.542 & 31.852 & 11.050 & 57.801 \\
    \midrule
    \multirow{3}{*}{GNN-MD}
     & MAE       & 2.280  & 2.370  & 3.512 & 3.695  & 6.641  & 2.378  & 7.031  & 2.709  & 4.136  & \underline{2.578} \\
     & Matching  & 0.803  & 0.555  & 1.216  & 1.038  & 0.386  & 0.966  & 0.920  & 0.893  & 1.194  & 1.414  \\
     & Stability & 54.475 & 68.613 & 40.984 & 42.480 & 81.831 & 49.239 & 47.555 & 61.802 & 39.067 & 49.306 \\
    \midrule
    \multirow{3}{*}{DenoisingLD}
     & MAE       & 2.501  & 3.138  & 4.055  & 3.942  & 7.051  & 2.218  & 7.128  & 3.588  & 4.431  & 2.811 \\
     & Matching  & 0.815  & 1.072  & 1.209  & 0.839  & 0.268  & 0.676  & 0.834  & 1.069  & 0.672  & 0.472 \\
     & Stability & 52.418 & 44.228 & 41.469 & 53.820 & 91.986 & 64.951 & 49.676 & 40.823 & 61.583 & 71.852 \\
    \midrule
    \multirow{3}{*}{NeuralMD-ODE}
     & MAE       & \underline{2.252} & \underline{1.878} & 3.858  & 3.656  & 6.675  & \underline{1.924} & 6.957  & \underline{2.191} & 3.921  & 3.039 \\
     & Matching  & 0.464 & \underline{0.428} & 1.062  & 0.928  & 0.337  & \underline{0.537} & 0.584 & 0.505  & 0.459 & 0.659 \\
     & Stability & 82.046 & \underline{81.401} & 47.328 & 49.438 & 86.430 & 75.533 & 69.775 & 71.436 & 75.692 & 76.065 \\
    \midrule
    \multirow{3}{*}{NeuralMD-SDE}
     & MAE       & 2.260  & 2.158  & \underline{3.395} & 3.765  & 6.646  & 2.061  & 7.038  & 2.345 & \underline{3.842} & 3.132 \\
     & Matching  & 0.615  & 0.696  & 0.962 & 1.076  & 0.167 & 0.615  & 0.749  & 0.521  & 0.741  & 0.444 \\
     & Stability & 67.464 & 59.109 & 50.108 & 49.700 & \underline{98.508} & 69.423 & 60.344 & 68.729 & 57.917 & \underline{77.801} \\
    \midrule
    \multirow{3}{*}{BioMD}
     & MAE       & 3.191  & 2.200  & 4.193  & \underline{3.362} & \textbf{4.251} & 2.273  & \textbf{5.163} & 2.535  & 5.156  & 4.243 \\
     & Matching  & \textbf{0.386} & \textbf{0.424} & \textbf{0.712} & \underline{0.778} & \underline{0.153} & 0.544 & \underline{0.477} & \underline{0.228} & \textbf{0.189} & \underline{0.095} \\
     & Stability & \textbf{87.15} & \textbf{83.08} & \textbf{64.43} & \underline{57.68} & 98.32 & \underline{78.05} & \underline{78.84} & \underline{94.42} & \textbf{96.53} & \textbf{100.00} \\
    \midrule
    \multirow{3}{*}{\makecell[l]{\textbf{\stpe{}} \\ \textbf{(Ours)}}}
     & MAE       & \textbf{2.035} & \textbf{1.642} & \textbf{3.316} & \textbf{2.670} & \underline{6.313} & \textbf{1.564} & \underline{6.386} & \textbf{1.648} & \textbf{3.700} & \textbf{2.073} \\
     & Matching  & \underline{0.393} & 0.438 & \underline{0.946} & \textbf{0.727} & \textbf{0.129} & \textbf{0.512} & \textbf{0.435} & \textbf{0.169} & \underline{0.205} & \textbf{0.071} \\
     & Stability & \underline{86.805} & 81.322 & \underline{54.635} & \textbf{60.448} & \textbf{99.383} & \textbf{79.612} & \textbf{79.210} & \textbf{97.833} & \underline{95.675} & \textbf{100.00} \\
    \bottomrule
    \end{tabular*}
\end{table}

\subsection{Molecular Dynamics}
On the ten single-trajectory tasks (\Cref{tbl:single_traj_results}), \stpe{} achieves the lowest MAE on 8 of 10 complexes and the best Matching and Stability on 6 complexes each, including one tie in Stability.
These improvements extend beyond the accuracy of individual atomic coordinates: the gains in Matching and Stability indicate better preservation of interatomic geometry and molecular conformation during trajectory prediction.
For example, on 4G3E, \stpe{} reduces MAE by 24.8\% while increasing Stability from 94.42\% to 97.83\%, compared with the best baseline for each metric.
On 1KTI and 4YUR, although BioMD obtains lower MAE, \stpe{} achieves better Matching and Stability, highlighting that coordinate accuracy and structural preservation capture complementary aspects of prediction quality.

\begin{table}[!t]
    \centering
    \caption{
    Results on three multi-trajectory binding dynamics predictions under the \textbf{sliding-window} (in80/out20) protocol. The \textbf{best} result in each column is shown in bold, and the \underline{second-best} is underlined.
    }
    \label{tbl:misato_results_sliding}
    \fontsize{8.5pt}{10.3pt}\selectfont
    \setlength{\tabcolsep}{1pt}
    \renewcommand{\arraystretch}{1.06}
    \begin{tabular*}{\linewidth}{@{\extracolsep{\fill}}lcccccccccccc@{}}
        \toprule
        \multirow{3}{*}{Method}
        & \multicolumn{4}{c}{MISATO-100}
        & \multicolumn{4}{c}{MISATO-1000}
        & \multicolumn{4}{c}{MISATO-All} \\
        \cmidrule(lr){2-5} \cmidrule(lr){6-9} \cmidrule(lr){10-13}
        & \multicolumn{2}{c}{Reconstruction}
        & \multicolumn{2}{c}{Validity}
        & \multicolumn{2}{c}{Reconstruction}
        & \multicolumn{2}{c}{Validity}
        & \multicolumn{2}{c}{Reconstruction}
        & \multicolumn{2}{c}{Validity} \\
        \cmidrule(lr){2-3} \cmidrule(lr){4-5}
        \cmidrule(lr){6-7} \cmidrule(lr){8-9}
        \cmidrule(lr){10-11} \cmidrule(lr){12-13}
        & MAE & RMSE & Matching & Stability
        & MAE & RMSE & Matching & Stability
        & MAE & RMSE & Matching & Stability \\
        \midrule
        VerletMD
        & 14.317 & 12.716 & 6.927 & 19.78
        & 27.374 & 37.649 & 10.042 & 20.10
        & 24.242 & 28.359 & 10.101 & 18.76 \\
        NeuralMD-ODE
        & 4.210 & 5.509 & 0.407 & 84.76
        & 4.548 & 4.810 & 0.446 & 84.69
        & 4.448 & 4.658 & 0.428 & 84.90 \\
        NeuralMD-SDE
        & 4.215 & 5.512 & 0.407 & 84.71
        & 4.555 & 4.816 & 0.446 & 84.59
        & 4.455 & 4.663 & 0.430 & 84.70 \\
        GNN-MD
        & 4.198 & 5.524 & 0.489 & 77.67
        & 4.500 & 4.691 & 0.553 & 75.06
        & 4.434 & 4.622 & 0.509 & 77.59 \\
        DenoisingLD
        & \underline{4.184} & \underline{5.499} & \underline{0.396} & \underline{85.39}
        & \underline{4.467} & \underline{4.676} & \underline{0.430} & \underline{85.42}
        & 4.400 & 4.607 & \underline{0.412} & \underline{85.64} \\
        BioMD
        & 4.747 & 5.564 & 0.471 & 80.28
        & 4.522 & 4.715 & 0.472 & 82.47
        & \underline{4.390} & \underline{4.598} & 0.420 & 85.15 \\
        \midrule
        \stpe{}
        & \textbf{4.138} & \textbf{4.337} & \textbf{0.386} & \textbf{86.33}
        & \textbf{3.979} & \textbf{4.259} & \textbf{0.377} & \textbf{86.92}
        & \textbf{3.989} & \textbf{4.278} & \textbf{0.376} & \textbf{87.04} \\
        \bottomrule
    \end{tabular*}
\end{table}

On the three multi-trajectory splits (\Cref{tbl:misato_results_sliding}), \stpe{} achieves the best results across all four metrics, reducing MAE, RMSE, and Matching by up to 10.9\%, 21.1\%, and 12.3\%, respectively, relative to the best baseline for each metric and split.
On MISATO-All, Stability reaches 87.04\%, exceeding the strongest baseline by 1.40 percentage points, alongside improvements in both coordinate reconstruction and interatomic distance matching.

Together, these results support the applicability of observation-adaptive spatiotemporal encoding to physical sequence modeling.
By incorporating information about state evolution into positional encoding, \stpe{} provides a useful inductive bias for modeling molecular motion.
The joint improvements in reconstruction and structural metrics suggest that this representation helps predict evolving configurations while preserving molecular conformation and structural stability within the evaluated prediction horizon.

\FloatBarrier

\subsection{Ablation Study}

\begin{table}[!t]
    \centering
    \caption{Ablation of positional encodings on ten single-trajectory MD
    complexes. Each metric is averaged across the ten complexes. The best
    result in each column is shown in bold.}
    \label{tbl:md_basic_pe_ablation}
    \fontsize{8.5pt}{10.3pt}\selectfont
    \setlength{\tabcolsep}{1pt}
    \renewcommand{\arraystretch}{1.12}
    \begin{tabular*}{\linewidth}{@{\extracolsep{\fill}}lccc@{}}
        \toprule
        Positional encoding & MAE $\downarrow$ & Matching $\downarrow$
        & Stability (\%) $\uparrow$ \\
        \midrule
        No PE                    & 3.9395 & 0.4597 & 79.9941 \\
        Spatial only             & 3.9624 & 0.5190 & 75.2563 \\
        Spatial + external time       & 3.8689 & 0.5202 & 74.9470 \\
        Spatial + learnable time & 4.0834 & 0.5058 & 75.6218 \\
        \midrule
        SpatiotemporalPE         & \textbf{3.1347} & \textbf{0.4025}
                                 & \textbf{83.4923} \\
        \bottomrule
    \end{tabular*}
\end{table}
\label{sec:ablation}

We compare \stpe{} with four positional encoding baselines on the ten single-trajectory MD complexes (\Cref{tbl:md_basic_pe_ablation}).
To isolate the effect of the time coordinate, we keep the spatial encoding fixed and compare intrinsic time $f_k$ with external time $t_k$ and learnable temporal embeddings indexed by $t_k$.

\stpe{} achieves the best results on all three metrics.
Replacing external time with intrinsic time reduces MAE by $18.98\%$ and Matching error by $22.63\%$, and increases Stability by $8.55$ percentage points.
Relative to No PE, the strongest baseline for Matching, the reduction in Matching error is $12.44\%$.
In this single-trajectory setting, test rollouts encounter external time coordinates unseen during training, which may explain the higher MAE of the learnable temporal PE baseline.
Appendix~\ref{app:additional_md_ablations} compares our estimator with direct accumulation of observation differences and examines the effect of noise estimation.

\subsection{Masked Video Modeling}

\begin{table}[!t]
    \centering
    \caption{HMDB51 classification accuracy (\%, $\uparrow$) across three splits. Mean denotes the average across the three splits. The best result in each column is shown in bold, and the second-best is underlined.}
    \label{tbl:hmdb51_mvm}
    \fontsize{8.5pt}{10.3pt}\selectfont
    \setlength{\tabcolsep}{1pt}
    \renewcommand{\arraystretch}{1.12}
    \begin{tabular*}{\linewidth}{@{\extracolsep{\fill}}lcccccccc@{}}
        \toprule
    Method
    & \multicolumn{2}{c}{Split 1}
    & \multicolumn{2}{c}{Split 2}
    & \multicolumn{2}{c}{Split 3}
    & \multicolumn{2}{c}{Mean} \\
    \cmidrule(lr){2-3}
    \cmidrule(lr){4-5}
    \cmidrule(lr){6-7}
    \cmidrule(lr){8-9}
    & Top-1 & Top-5
    & Top-1 & Top-5
    & Top-1 & Top-5
    & Top-1 & Top-5 \\
    \midrule
    VideoMAE
    & 51.046 & 79.216
    & \underline{47.974} & \underline{81.046}
    & 46.863 & 80.654
    & 48.628 & 80.305 \\
    Vanilla RoPE
    & \textbf{51.961} & \underline{80.784}
    & 45.948 & 79.477
    & 48.627 & 80.000
    & 48.845 & 80.087 \\
    TAD RoPE
    & 51.569 & 79.673
    & 46.863 & 80.654
    & \underline{48.824} & \underline{80.850}
    & \underline{49.085} & \underline{80.392} \\
    M-RoPE
    & 46.601 & 77.320
    & 42.353 & 77.124
    & 43.333 & 77.778
    & 44.096 & 77.407 \\
    \midrule
    \stpe{}
    & \underline{51.765} & \textbf{80.850}
    & \textbf{49.673} & \textbf{81.765}
    & \textbf{49.346} & \textbf{83.007}
    & \textbf{50.261} & \textbf{81.874} \\
    \bottomrule
    \end{tabular*}
\end{table}

\Cref{tbl:hmdb51_mvm} reports downstream action-recognition accuracy on the three official HMDB51 splits after masked video pretraining.
We compare \stpe{} with VideoMAE~\citep{tong2022videomae}, Vanilla RoPE~\citep{su2021roformer}, TAD RoPE~\citep{gao2024tcllava}, and M-RoPE~\citep{wang2024qwen2vl}.

\stpe{} achieves the highest mean Top-1 and Top-5 accuracy among the evaluated methods.
Compared with VideoMAE, mean Top-1 accuracy increases from $48.628\%$ to $50.261\%$, while mean Top-5 accuracy increases from $80.305\%$ to $81.874\%$, corresponding to absolute gains of $1.63$ and $1.57$ percentage points, respectively.
It also outperforms TAD RoPE, the strongest RoPE baseline, by $1.176$ and $1.482$ percentage points in mean Top-1 and Top-5 accuracy, respectively.

The improvements over VideoMAE are consistent across all three splits and both metrics, with the largest gains on split 3: $2.483$ percentage points in Top-1 and $2.353$ percentage points in Top-5 accuracy.
Across all evaluated methods, \stpe{} achieves the highest Top-1 accuracy on splits 2 and 3 and the highest Top-5 accuracy on all three splits.
On split 1, Vanilla RoPE achieves slightly higher Top-1 accuracy, exceeding \stpe{} by $0.196$ percentage points.
These results support the effectiveness of the intrinsic time coordinate for downstream action recognition following masked video pretraining.

\FloatBarrier
\section{Conclusion}

We revisit the measurement of time from the perspective of state changes.
Specifically, we use the system's own state changes as the reference for an intrinsic time coordinate, which we combine with spatial coordinates to construct \stpe{}.
Our experiments demonstrate the effectiveness of \stpe{} across both microscopic molecular dynamics and macroscopic video modeling.
On three multi-trajectory MD benchmarks, \stpe{} achieves the best results across all four metrics, reducing MAE by up to 10.9\% relative to the strongest baseline on each benchmark.
In single-trajectory MD experiments, replacing external time with intrinsic time while keeping the spatial encoding fixed reduces average MAE by 18.98\%.
For video action recognition, \stpe{} improves mean top-1 accuracy from 48.63\% to 50.26\%.
Our findings suggest that using a system's own state changes as a measure of time offers a promising perspective on spatiotemporal perception in physical intelligence.

\FloatBarrier

\renewcommand*{\bibfont}{\small}
\printbibliography

\clearpage
\appendix
\renewcommand*{\theHtable}{S\arabic{table}}
\renewcommand*{\theHfigure}{S\arabic{figure}}
\section{Notation}
\label{app:notation}

\paragraph{Notation scope.}
Table~\ref{tab:notation} summarizes the notation used throughout the paper. Symbols introduced only for a task-specific instantiation or a local derivation are defined where they first appear and are not included in the table.

\begin{table}[H]
    \centering
    \caption{Summary of the main notation used in this paper.}
    \label{tab:notation}
    \fontsize{8.5pt}{10.3pt}\selectfont
    \setlength{\tabcolsep}{3pt}
    \renewcommand{\arraystretch}{1.14}
    \begin{tabular*}{\linewidth}{@{\extracolsep{\fill}}p{0.235\linewidth}p{0.725\linewidth}@{}}
        \toprule
        \textbf{Symbol} & \textbf{Definition} \\
        \midrule

        \multicolumn{2}{l}{\textit{Indices and Dimensions}} \\
        $i,j$ &
        Token indices. \\

        $k,\ell$ &
        Observation indices. \\

        $N$ &
        Number of tokens. \\

        $K$ &
        Number of observations in the input sequence. \\

        $d_o$ &
        Dimensionality of an observation or latent state. \\

        $M_{\mathrm{pos}}$ &
        Number of positional axes in the Spatiotemporal Coordinate $\tau$. \\

        \midrule
        \multicolumn{2}{l}{\textit{State-space Formulation}} \\
        $O_k\in\mathbb{R}^{d_o}$ &
        Observation. \\
        
        $\mathcal{O}=\{O_k\}_{k=1}^{K}$ &
        Task-dependent observation sequence. \\

        $S_k\in\mathbb{R}^{d_o}$ &
        Latent state. \\

        $\Delta O_k=O_{k+1}-O_k$ &
        Observable difference. \\

        $\Delta S_k=S_{k+1}-S_k$ &
        Latent state variation. \\

        $\epsilon_k$ &
        Observation noise. \\

        $r_k$ &
        Local per-dimension variance of the observation noise. \\

        $I_{d_o}$ &
        Identity matrix of size $d_o\times d_o$. \\

        \midrule
        \multicolumn{2}{l}{\textit{Coordinates}} \\
        $t_k$ &
        External time coordinate. \\

        $\Delta t_k=t_{k+1}-t_k$ &
        External time interval. \\

        $g_i$ &
        Task-dependent spatial coordinate of token $i$. \\

        $f_k$ &
        Intrinsic time coordinate at external time $t_k$. \\

        $\Delta f_k=f_{k+1}-f_k$ &
        Intrinsic time interval. \\

        $\alpha_k$ &
        Temporal Scaling Coefficient. \\

        $\tau_{i,k}=\tau(g_i,f_k)$ &
        Spatiotemporal Coordinate of token $i$ at external time $t_k$. \\

        \midrule
        \multicolumn{2}{l}{\textit{Coordinate Estimation Parameters}} \\
        $v_k$ &
        Dimension-normalized magnitude of the observation difference. \\

        $W_k$ &
        Local temporal window. \\

        $\lambda$ &
        Global state-variation scale. \\

        \bottomrule
    \end{tabular*}
\end{table}

\section{Pointwise Maximum Likelihood Estimation}
\label{sec:appendix_alpha}

We derive the unconstrained pointwise estimate of $\alpha_k$ from a single observation difference $\Delta O_k$, treating $r_k$ and $\lambda$ as given.
Let $\sigma_k^2=\lambda\alpha_k\Delta t_k+2r_k$ denote the variance of each component of $\Delta O_k$ in \Cref{eq:DeltaODist}.
Since $\Delta O_k/\sigma_k\sim\mathcal{N}(0,I_{d_o})$, the squared norm satisfies
\begin{equation}
    \frac{\|\Delta O_k\|_2^2}{\sigma_k^2}
    =
    \frac{d_o v_k^2}{\sigma_k^2}
    \sim
    \chi^2_{d_o}.
\end{equation}
Equivalently, in the shape--scale parameterization,
\begin{equation}
    v_k^2
    \sim
    \Gamma
    \left(
    \frac{d_o}{2},
    \frac{2\sigma_k^2}{d_o}
    \right).
\end{equation}
Up to terms independent of $\alpha_k$, the negative log-likelihood of $v_k^2$ is
\begin{equation}
    \ell_k(\alpha_k)
    =
    \frac{d_o}{2}\log\sigma_k^2
    +
    \frac{d_o v_k^2}{2\sigma_k^2}.
\end{equation}
Differentiating with respect to \(\alpha_k\) gives
\begin{equation}
    \frac{\partial \ell_k(\alpha_k)}{\partial \alpha_k}
    =
    \frac{d_o \lambda \Delta t_k}{2}
    \left(
    \frac{1}{\sigma_k^2}
    -
    \frac{v_k^2}{(\sigma_k^2)^2}
    \right).
\end{equation}
For $v_k^2>0$, setting the derivative to zero gives $\sigma_k^2=v_k^2$.
The unconstrained pointwise estimates of $\alpha_k$ and $\Delta f_k$ are therefore
\begin{equation}
\label{eq:AlphaPointwise}
    \alpha_k^{\mathrm{pt}}=\frac{v_k^2-2r_k}{\lambda\Delta t_k},
    \qquad
    \Delta f_k^{\mathrm{pt}}
    =\alpha_k^{\mathrm{pt}}\Delta t_k
    =\frac{v_k^2-2r_k}{\lambda}.
\end{equation}
To obtain the window estimate in \Cref{eq:AlphaWindowDef}, we replace $v_k^2$ in $\alpha_k^{\mathrm{pt}}$ with the average of $v_m^2$ over $m\in W_k$ and enforce $\alpha_k\geq 0$.
\section{Parameter Estimation of \texorpdfstring{$\alpha$}{alpha}} \label{sec:appendix_param}
Here, we provide the detailed parameter estimation methods for \Cref{eq:AlphaWindowDef}, which requires three quantities to be specified from data: the task-dependent observation $O_k$, the observation-noise variance $r_k$, and the global state-variation scale parameter \(\lambda\).

\paragraph{Instantiation of the observation $O_k$.}
The scalar variation statistic $v_k$ is defined as $v_k=\frac{1}{\sqrt{d_o}}\|\Delta O_k\|_2$. Therefore, the key task-specific choice here is the instantiation of the observation $O_k$.

In molecular dynamics, $O_k$ is constructed directly from the aligned ligand coordinates at external time $t_k$ and the fixed protein context, as described in the molecular dynamics instantiation. The intrinsic time coordinate is estimated from these geometric observations without gradient propagation. 

In video, the observation is instantiated from visual patch features. Let
\(
    F_k^{\mathrm{Vid}} \in \mathbb{R}^{N_p \times d_p}
\)
denote the patch-feature tensor extracted from the frame at external time $t_k$, where $N_p$ is the number of visual patches and $d_p$ is the feature dimension of each patch. We define
\begin{equation}
    O_k = \mathrm{vec}\!\left(F_k^{\mathrm{Vid}}\right) \in \mathbb{R}^{d_o},
    \qquad d_o = N_p d_p,
\end{equation}
where $\mathrm{vec}(\cdot)$ denotes vectorization. In the video setting, the intrinsic time coordinate is driven by the evolution of visual token features rather than by frame indices alone.

\paragraph{Noise estimation $r_k$.}
In the observation model \Cref{eq:ObsDef}, the observation noise is modeled with covariance $r_k I_{d_o}$. Accordingly, $r_k$ should be estimated as a scalar per-dimension noise variance from the vector-valued observation sequence. To this end, we perform a wavelet decomposition along the temporal dimension, following the multiresolution wavelet framework~\citep{mallat1989theory}. For each observation dimension $a \in \{1,\dots,d_o\}$, let
\begin{equation}
    \{O_k^{(a)}\}_{k=1}^{K}
    \longrightarrow
    \{c_{A,J}^{(a)}, c_{D,J}^{(a)}, c_{D,J-1}^{(a)}, \dots, c_{D,1}^{(a)}\}
\end{equation}
denote the wavelet decomposition of the $a$-th scalar component of the observation sequence, where $c_{A,J}^{(a)}$ is the approximation coefficient at level $J$ and $c_{D,j}^{(a)}$ is the detail coefficient at level $j$. 

For each time window centered at $t_k$, we collect the corresponding first-level detail coefficients into
\begin{equation}
    D_k^{(a)} = \{d_m^{(a)} \in c_{D,1}^{(a)} \mid m \in W_k\}.
\end{equation}
We then estimate the local per-dimension noise variance using the median absolute deviation (MAD) scaled for Gaussian noise,
\begin{equation}
    r_k^{(a)} = \left(\frac{\mathrm{MAD}\!\left(D_k^{(a)}\right)}{0.6745}\right)^2,
\end{equation}
where
\begin{equation}
    \mathrm{MAD}\!\left(D_k^{(a)}\right)
    =
    \mathrm{median}_{d \in D_k^{(a)}}
    \left|
    d -
    \mathrm{median}_{d' \in D_k^{(a)}}(d')
    \right|.
\end{equation}
For $Z\sim\mathcal{N}(0,1)$, $\operatorname{median}(|Z|)\approx 0.6745$, so dividing the MAD by $0.6745$ estimates the standard deviation of Gaussian noise~\citep{donoho1994ideal,rousseeuw1993alternatives}.
Finally, we aggregate the component-wise estimates into a single scalar noise variance:
\begin{equation}
    r_k = \frac{1}{d_o}\sum_{a=1}^{d_o} r_k^{(a)}.
\end{equation}
This yields a robust local estimate of the average per-dimension observation-noise variance.

\paragraph{Global calibration of the state-variation scale \(\lambda\).}
The parameter \(\lambda\) controls the global second-order scale of latent state variation in the state-variation assumption \Cref{eq:VariationModel}. Following \Cref{eq:AlphaWindowDef}, we first define the variation magnitude after noise removal as
\begin{equation}
    \gamma_k = \frac{1}{|W_k|}\sum_{m \in W_k} v_m^2 - 2r_k.
\end{equation}
The scale $\lambda$ is shared across all transitions within the current input context and is recalibrated whenever that context is encoded. We estimate it from the typical scale of $\gamma_k/\Delta t_k$ over the current context:
\begin{equation}
    \lambda = \mathrm{median}_k \left( \frac{\gamma_k}{\Delta t_k} \right).
\end{equation}
With this choice, \(\lambda\) provides a robust global calibration of the state-variation magnitude.

\section{Molecular Dynamics Experimental Details}
\label{app:md_setup}

MISATO~\citep{siebenmorgen2024misato} is derived from experimentally resolved protein--ligand complexes in PDBbind, with structures refined using semi-empirical quantum mechanics.
Its production molecular dynamics simulations were performed for $10\,\mathrm{ns}$ in the NVT ensemble, with a constant number of particles, volume, and temperature.
The first $2\,\mathrm{ns}$ were discarded as equilibration, and the remaining $8\,\mathrm{ns}$ were stored as 100 snapshots for each complex.

For \emph{single-trajectory prediction}, each 100-snapshot trajectory is split temporally into the first 80 snapshots for training and the last 20 for testing, following NeuralMD. For \emph{multi-trajectory prediction}, MISATO-100 and MISATO-1000 are obtained by randomly sampling 100 and 1{,}000 complexes and splitting them 80\%/10\%/10\% into train/validation/test. MISATO-All uses the official split shipped with the dataset; after removing complexes with peptide ligands, the resulting split contains 13{,}066 training, 1{,}357 validation, and 1{,}357 test complexes. We use three random seeds (0, 42, and 123) for our MD experiments.

\section{Molecular Dynamics Implementation Details}
\label{app:md_implementation}

\paragraph{Inertial frame.}
Following InertialAR~\citep{li2026inertialar}, we express the ligand trajectory and protein context in a shared inertial frame and transform predictions back to the original coordinate system to preserve SE(3)-equivariance.

\paragraph{Context-only computation.}
The local windows and intrinsic time coordinates are constructed using only the current input context, containing observed and previously predicted frames. We recompute the coordinates before each autoregressive prediction update, without using future ground-truth information.

\paragraph{Three-branch coordinate fusion.}
We independently compute intrinsic time coordinates from global ligand motion, internal conformational changes, and ligand-protein contact variations, and fuse them by averaging:
\begin{equation}
    f_k
    =
    \frac{
        f_k^{\mathrm{global}}
        +
        f_k^{\mathrm{internal}}
        +
        f_k^{\mathrm{contact}}
    }{3}.
    \label{eq:md_f_fusion}
\end{equation}
Since each branch has nonnegative intrinsic time intervals, the fused interval is zero only when all three branch intervals are zero simultaneously. In the single-trajectory MD experiments, the fraction of zero-length fused intervals is only $0.36\%$, excluding the initial positions where the coordinates are zero by construction.
\section{Additional Molecular Dynamics Ablations}
\label{app:additional_md_ablations}

\subsection{Simple Coordinate Baselines}
\label{app:full_md_ablation}

We test whether directly accumulating observation differences is sufficient to obtain the gains reported in \Cref{sec:ablation}.
SimpleV1 uses $\alpha_k=v_k/(\lambda\Delta t_k)$, while SimpleV2 uses $\alpha_k=v_k^2/(\lambda\Delta t_k)$.
Both baselines construct $f_k$ by cumulatively summing $\Delta f_k=\alpha_k\Delta t_k$ without the local-window averaging or noise correction used by \stpe{}.
Both retain the architecture and training configuration of the full model.

\begin{table}[H]
    \centering
    \caption{
    Comparison with baselines that directly accumulate observation differences,
    averaged over all ten single-trajectory complexes.
    Lower MAE and Matching are better, while higher Stability is better.
    The best result for each metric is shown in bold.
    }
    \label{tbl:md_ablation_average}
    \fontsize{8.5pt}{10.3pt}\selectfont
    \setlength{\tabcolsep}{1pt}
    \renewcommand{\arraystretch}{1.26}
    \begin{tabular*}{\linewidth}{@{\extracolsep{\fill}}lccc@{}}
        \toprule
        Method & MAE $\downarrow$ & Matching $\downarrow$ & Stability $\uparrow$ \\
        \midrule
        SimpleV1 & 4.048 & 0.504 & 75.791 \\
        SimpleV2 & 4.043 & 0.494 & 77.245 \\
        Full \stpe{} & \textbf{3.135} & \textbf{0.403} & \textbf{83.492} \\
        \bottomrule
    \end{tabular*}
\end{table}

\begin{table}[H]
    \centering
    \caption{
    Complete comparison with the simple cumulative coordinate baselines. Each entry reports MAE\,/\,Matching\,/\,Stability. The best result for each metric on each complex is shown in bold.
    }
    \label{tbl:simple_coordinate_full}
    \fontsize{8.5pt}{10.3pt}\selectfont
    \setlength{\tabcolsep}{1pt}
    \renewcommand{\arraystretch}{1.26}
    \begin{tabular*}{\linewidth}{@{\extracolsep{\fill}}lccc@{}}
        \toprule
        Complex
        & SimpleV1
        & SimpleV2
        & Full \stpe{} \\
        \midrule
        5WIJ
        & 3.958 / 0.499 / 77.825
        & 4.045 / 0.477 / 77.836
        & \textbf{2.035 / 0.393 / 86.805} \\

        4ZX0
        & 1.931 / 0.470 / 78.335
        & 2.209 / 0.446 / 80.635
        & \textbf{1.642 / 0.438 / 81.322} \\

        3EOV
        & 3.928 / 0.998 / 52.163
        & 3.615 / 0.964 / 52.882
        & \textbf{3.316 / 0.946 / 54.635} \\

        4K6W
        & 3.309 / 0.856 / 52.991
        & 3.196 / 0.891 / 50.989
        & \textbf{2.670 / 0.727 / 60.448} \\

        1KTI
        & 6.444 / 0.145 / 98.981
        & 6.518 / 0.159 / 98.765
        & \textbf{6.313 / 0.129 / 99.383} \\

        1XP6
        & 2.541 / 0.513 / 76.003
        & 2.090 / 0.527 / 75.614
        & \textbf{1.564 / 0.512 / 79.612} \\

        4YUR
        & 7.117 / 0.484 / 76.138
        & 7.252 / 0.551 / 73.456
        & \textbf{6.386 / 0.435 / 79.210} \\

        4G3E
        & \textbf{1.569} / 0.280 / 90.261
        & 1.668 / 0.220 / 94.979
        & 1.648 / \textbf{0.169 / 97.833} \\

        6B7F
        & 3.868 / 0.574 / 60.425
        & 4.025 / 0.480 / 73.200
        & \textbf{3.700 / 0.205 / 95.675} \\

        3B9S
        & 5.818 / 0.225 / 94.792
        & 5.814 / 0.222 / 94.097
        & \textbf{2.073 / 0.071 / 100.000} \\

        \midrule
        Average
        & 4.048 / 0.504 / 75.791
        & 4.043 / 0.494 / 77.245
        & \textbf{3.135 / 0.403 / 83.492} \\
        \bottomrule
    \end{tabular*}
\end{table}

\Cref{tbl:md_ablation_average} reports averages over the ten single-trajectory complexes, and \Cref{tbl:simple_coordinate_full} reports the results for each complex.
Relative to the stronger simple baseline for each metric, \stpe{} reduces MAE by $22.5\%$ and Matching error by $18.5\%$ and improves Stability by $8.1\%$.
It outperforms both baselines on all ten complexes in Matching and Stability and on nine in MAE.
These results show that local averaging and noise correction together improve on direct accumulation of observation differences.

\FloatBarrier
\subsection{Noise-estimation Ablation}

We compare the full single-trajectory \stpe{} results from \Cref{tbl:simple_coordinate_full} with a variant that retains the same local-window averaging and sets $r_k=0$. As shown in \Cref{tbl:noise_estimation_ablation}, noise estimation reduces MAE by approximately $18.9\%$ and Matching by $24.6\%$, while increasing Stability by $10.23$ percentage points. The variant without noise estimation remains a lighter-weight alternative because it avoids the wavelet-based noise-estimation step.

\begin{table}[H]
    \centering
    \caption{
    Ablation of noise estimation, averaged over the ten single-trajectory molecular complexes.
    }
    \label{tbl:noise_estimation_ablation}
    \fontsize{8.5pt}{10.3pt}\selectfont
    \setlength{\tabcolsep}{1pt}
    \renewcommand{\arraystretch}{1.15}
    \begin{tabular*}{\linewidth}{@{\extracolsep{\fill}}lccc@{}}
        \toprule
        Method
        & MAE $\downarrow$
        & Matching $\downarrow$
        & Stability (\%) $\uparrow$ \\
        \midrule
        \stpe{} without noise estimation
        & 3.864 & 0.534 & 73.260 \\
        \stpe{} with noise estimation
        & \textbf{3.135} & \textbf{0.403} & \textbf{83.492} \\
        \bottomrule
    \end{tabular*}
\end{table}

\FloatBarrier
\section{Additional Video Understanding Results}
\label{app:video_understanding}

We further evaluate \stpe{} on Video-MME~\citep{fu2025videomme} under a controlled VideoWeave-style fine-tuning setting~\citep{durante2026videoweave}. Both VideoRoPE and \stpe{} use the vision encoder from Qwen2-VL-7B and the Qwen2-7B language model~\citep{wang2024qwen2vl,yang2024qwen2technicalreport}. We construct 10,000 training samples from WebVid-10M~\citep{bain2021frozen} following the VideoWeave data-construction protocol. Each sample combines $L=2$ video-caption pairs, with eight uniformly sampled frames per video, yielding 16 frames per input; the concatenated captions provide textual supervision.

Both variants use the same backbone, training data, optimizer, and LoRA configuration. They are fine-tuned for one epoch with a learning rate of $1\times10^{-5}$ and rank-16 LoRA updates applied to the query and key projections. The only difference lies in the time coordinate used by RoPE: VideoRoPE uses the frame index as its external time coordinate, whereas \stpe{} uses the intrinsic time coordinate $f_k$.

\clearpage
\begin{table}[H]
    \centering
    \caption{
        Video-MME results under the controlled VideoWeave-style fine-tuning
        setting. Both models are fine-tuned with \(L=2\), learning rate
        \(1\times10^{-5}\), one training epoch, and rank-\(16\) LoRA
        updates on \(q,k\). We report multiple-choice accuracy
        (\%, \(\uparrow\)) overall and for short, medium, and long videos.
        The better result in each column is shown in bold.
    }
    \label{tab:videomme_main}
    \fontsize{8.5pt}{10.3pt}\selectfont
    \setlength{\tabcolsep}{1pt}
    \renewcommand{\arraystretch}{1.1}
    \begin{tabular*}{\linewidth}{@{\extracolsep{\fill}}lcccc@{}}
        \toprule
        Method & Overall & Short & Medium & Long \\
        \midrule
        VideoRoPE & 43.85 & 51.11 & 40.56 & 39.89 \\
        \stpe{} & \textbf{44.63} & \textbf{52.22}
                 & \textbf{40.67} & \textbf{41.00} \\
        \midrule
        \(\Delta\) & +0.78 & +1.11 & +0.11 & +1.11 \\
        \bottomrule
    \end{tabular*}
\end{table}

\begin{table}[H]
    \centering
    \caption{
        Video-MME results by task type. All scores are multiple-choice
        accuracy (\%, \(\uparrow\)). \(\Delta\) denotes the difference
        between \stpe{} and VideoRoPE in percentage points. The better
        result is shown in bold; ties are bolded for both methods.
    }
    \label{tab:videomme_tasktype}
    \fontsize{8.5pt}{10.3pt}\selectfont
    \setlength{\tabcolsep}{1pt}
    \renewcommand{\arraystretch}{1.1}
    \begin{tabular*}{\linewidth}{@{\extracolsep{\fill}}lccc@{}}
        \toprule
        Task Type & VideoRoPE & \stpe{} & \(\Delta\) \\
        \midrule
        Temporal Perception & \textbf{43.64} & 40.00 & -3.64 \\
        Spatial Perception & \textbf{55.56} & \textbf{55.56} & +0.00 \\
        Attribute Perception & 46.40 & \textbf{48.20} & +1.80 \\
        Action Recognition & \textbf{38.34} & 37.70 & -0.64 \\
        Object Recognition & 39.83 & \textbf{42.66} & +2.83 \\
        OCR Problems & 39.57 & \textbf{40.29} & +0.72 \\
        Counting Problem & 29.85 & \textbf{30.97} & +1.12 \\
        Temporal Reasoning & 37.29 & \textbf{38.98} & +1.69 \\
        Spatial Reasoning & \textbf{57.14} & \textbf{57.14} & +0.00 \\
        Action Reasoning & 43.86 & \textbf{44.21} & +0.35 \\
        Object Reasoning & 42.73 & \textbf{43.17} & +0.44 \\
        Information Synopsis & 66.25 & \textbf{66.56} & +0.31 \\
        \bottomrule
    \end{tabular*}
\end{table}

As reported in \Cref{tab:videomme_main}, \stpe{} improves the overall Video-MME accuracy from \(43.85\%\) to \(44.63\%\), corresponding to a gain of \(0.78\) percentage points. Improvements are observed across all three video-length subsets: \(+1.11\) points on short videos, \(+0.11\) points on medium videos, and \(+1.11\) points on long videos. The gains are therefore most pronounced on the short- and long-video subsets, while performance on medium-length videos remains nearly unchanged.

The task-type breakdown in \Cref{tab:videomme_tasktype} provides a more detailed view of the improvement. Among the 12 task categories, \stpe{} outperforms VideoRoPE on eight, matches it on two, and underperforms it on two. The largest improvements occur in Object Recognition (\(+2.83\)), Attribute Perception (\(+1.80\)), Temporal Reasoning (\(+1.69\)), and Counting Problem (\(+1.12\)). Smaller gains are also obtained on OCR Problems, Action Reasoning, Object Reasoning, and Information Synopsis. Spatial Perception and Spatial Reasoning remain unchanged, whereas Temporal Perception and Action Recognition decrease by \(3.64\) and \(0.64\) points, respectively.

Overall, replacing the external time coordinate with \(f_k\) produces a consistent aggregate improvement, although its effect varies across task types. In particular, the gain on Temporal Reasoning supports the utility of encoding observation-dependent state evolution, while the decline on Temporal Perception suggests that the intrinsic time coordinate does not uniformly benefit tasks that rely more directly on literal temporal cues.

\end{document}